\RequirePackage[T1]{fontenc}
\documentclass[letterpaper,10pt,conference]{ieeeconf}
\IEEEoverridecommandlockouts
\usepackage{graphicx}
\graphicspath{{figures/}}
\usepackage{amsmath,amssymb,amsfonts}
\usepackage{booktabs,multirow}
\usepackage{subcaption}
\usepackage{cite}
\usepackage{xcolor}
\usepackage[hidelinks]{hyperref}
\usepackage[capitalise,noabbrev]{cleveref}
\crefname{section}{Sec.}{Secs.}
\Crefname{section}{Section}{Sections}
\crefname{table}{Table}{Tables}
\crefname{figure}{Fig.}{Figs.}

\newcommand{\MPJPEr}{\text{MPJPE}_{\text{hip}}}
\newcommand{\MPJPEn}{\text{MPJPE}_{\text{neck}}}
\newcommand{\MPJPEa}{\text{MPJPE}_{\text{abs}}}
\newcommand{\PAMPJPE}{\text{PA-MPJPE}}

\DeclareRobustCommand{\draft}[1]{#1}

\makeatletter
\providecommand{\@LN}[2]{}
\providecommand{\@LN@col}[1]{}
\makeatother

\title{\LARGE\bf EgoReal: Scaling Egocentric 3D Human Pose Estimation in the Wild}
\hypersetup{pdftitle={EgoReal: Scaling Egocentric 3D Human Pose Estimation in the Wild},
  pdfauthor={Hairong Qu, Hongyu Ma, Shiqi Zhao, Kai Shi, Hai Zhang, Peng Yin}}
\author{Hairong~Qu$^{1,2}$, Hongyu~Ma$^{1}$, Shiqi~Zhao$^{1}$, Kai~Shi$^{1}$, Hai~Zhang$^{2}$, and Peng~Yin$^{1}$%
\thanks{$^{1}$City University of Hong Kong, Hong Kong SAR, China.}%
\thanks{$^{2}$Beihang University, Beijing, China.}%
\thanks{Date: 2026/10/17.}%
\thanks{Submitted to the IEEE for possible publication. Copyright may be transferred without notice, after which this version may no longer be accessible.}}
\begin{document}
\maketitle
\thispagestyle{empty}
\pagestyle{empty}
\begin{abstract}
Recovering the wearer's 3D body from everyday egocentric video requires
supervision that is difficult to acquire outside capture studios. Short
stereo baselines and severe occlusion make 2D observations incomplete and
unstable. We present EgoReal, combining a supervision pipeline, a dataset
and a model for 3D human pose recovery from one fisheye stereo pair.
The pipeline starts with approximately 30k manually annotated images to
initialise a 2D extractor. Joint multiview SMPL fitting and human review of
continuous clips produce accepted coordinates and 3D pseudo-labels, which
iteratively improve the extractor and expand the labelled pool.
\draft{The resulting corpus contains 2.0 million synchronised samples from
127 subjects and 18 activities, with four fisheye images per sample.}
EgoRealMesh uses this supervision to recover the body from one stereo pair.
It combines shared 2D observations without calibration input with calibrated
rays in joint tokens, explicitly accounting for each camera setup during
3D lifting. On the UnrealegoRW benchmark, using target calibration but no
benchmark images or pose labels for training, the pipeline trained with
optical motion capture (MoCap) data and EgoReal achieves 121.3\,mm hip-relative
MPJPE, compared with 144.3\,mm for training on MoCap alone. MoCap validation
accuracy remains comparable, supporting transfer across capture setups.
Data, labels and code are planned for release.
\end{abstract}

\begin{keywords}
Datasets for Human Motion, Human and Humanoid Motion Analysis and Synthesis,
Deep Learning for Visual Perception.
\end{keywords}
\section{Introduction}
\label{sec:intro}

\begin{figure*}[t]
    \centering
    \includegraphics[width=\textwidth]{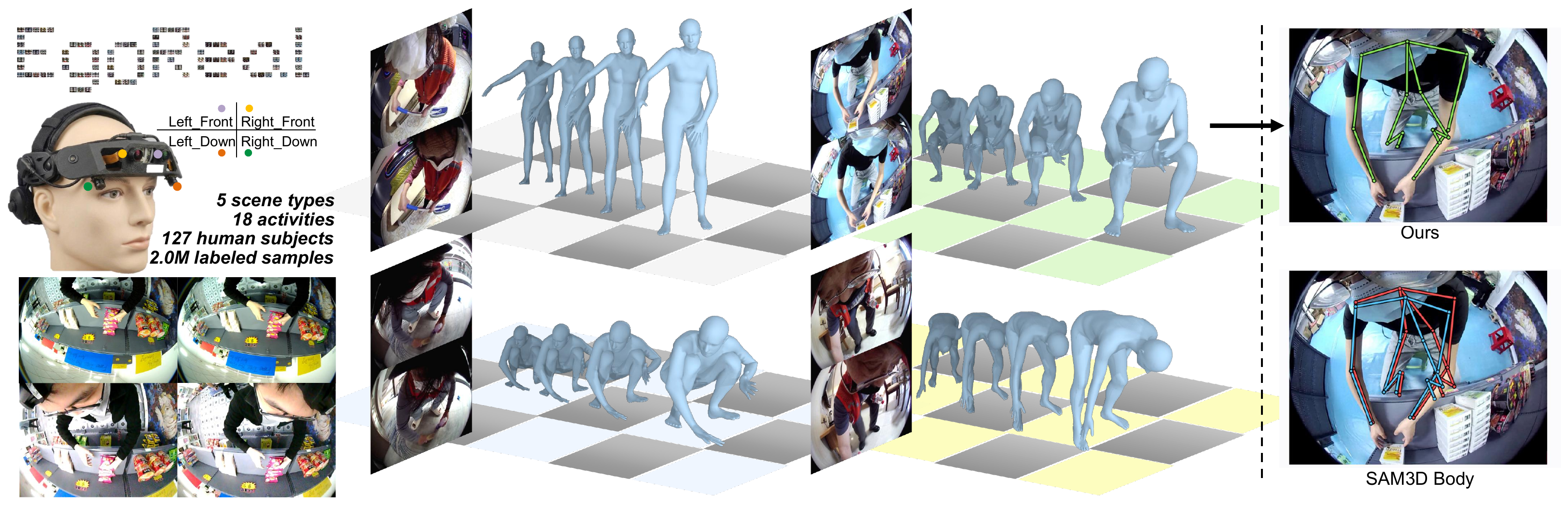}
    \caption{\textbf{Capture and stereo recovery.} Four views build supervision;
EgoRealMesh uses one downward pair. Right: ours (green) and per-view
SAM~3D~Body~\cite{yang2026sam3dbody} (red/blue), projected into the front left view.}
\label{fig:teaser}
\end{figure*}

Cameras worn on the head can capture the wearer's motion in everyday environments,
supporting motion analysis and collection of human demonstrations
\cite{qiu2025humanoid,grauman2021ego4d}. A downward fisheye stereo pair offers
wide body coverage in a wearable form
\cite{rhodin2016egocap,kang2023ego3dpose}, but learning from this view requires
3D supervision under distortion at close range, short baselines and severe
occlusion. We ask how incomplete, unstable 2D observations can yield scalable
3D supervision for recovery from one stereo pair.

\begin{figure}[t]
\centering
\includegraphics[width=\columnwidth]{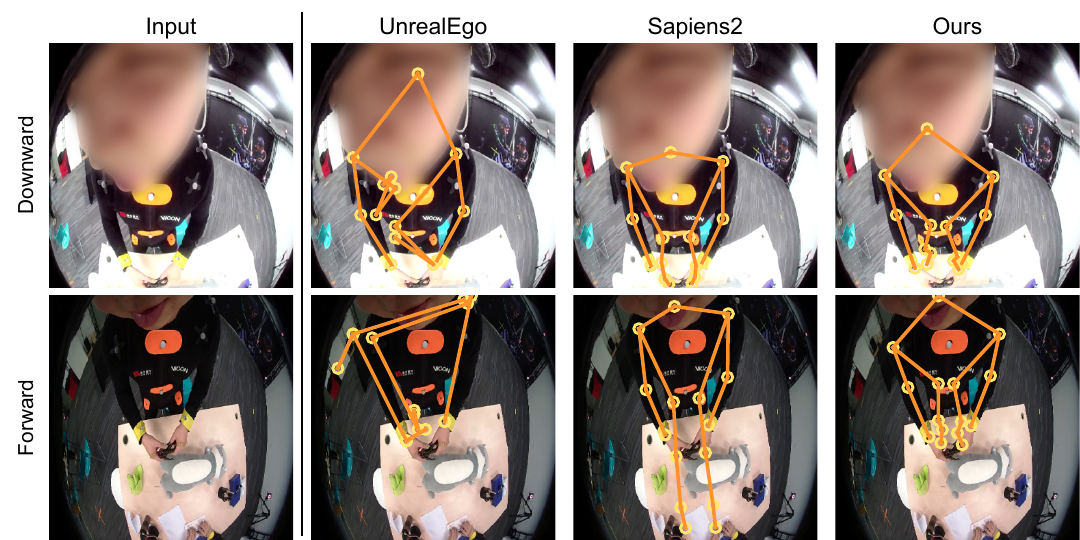}
\caption{\textbf{2D predictions on our setup.} UnrealEgo, Sapiens2 and ours
on downward and forward views, with native landmarks and no confidence filtering.}
\label{fig:sapiens_cases}
\end{figure}

Obtaining reliable 2D observations is the first challenge. The original
UnrealEgo~\cite{unrealego} releases a stereo heatmap estimator trained with
synthetic egocentric supervision. Its released checkpoint produces misplaced and collapsed body landmarks
on our recordings (\cref{fig:sapiens_cases}). Sapiens2~\cite{khirodkarsapiens2},
a general-purpose human pose estimator pretrained on real human
imagery, provides useful
predictions for visible joints from a single image, but remains unreliable on
severely occluded or weakly observed joints in our fisheye views. These
predictions lack the complete body observations needed for fitting. We
initialise an extractor for the target domain with approximately 30k manually annotated
images, then refine it with verified coordinates.

The second gap is between 2D observations and 3D labels. With correct
correspondences, calibrated rays can be triangulated in nondegenerate
geometry. With our short baseline, however, localisation errors cause
large depth errors, while missing correspondences prevent independent
triangulation of individual joints from producing a complete body. We instead explain
the available views with shared SMPL parameters: the body model couples
joint estimates, and temporal regularisation links neighbouring poses.
Pose priors and the constraint between the head and camera stabilise this recovery where
the image evidence is incomplete.
This coupling allows observations of visible body parts to constrain missing joints through shared structure and motion across neighbouring frames.

EgoReal connects these two gaps through an iterative supervision procedure.
Starting from the manually initialised extractor, candidate 2D observations from four synchronised views drive
joint SMPL fitting with body and temporal priors. Reviewers inspect continuous
clips to accept coordinates supported by context, including some predictions
with low model scores, and reject inconsistent estimates. Accepted coordinates
and fitted 3D pseudo-labels support further extractor training and expansion
of the labelled pool (\cref{sec:method}).

EgoRealMesh then learns to recover the body from just one stereo pair (\cref{fig:teaser}). Its two stages extract shared 2D observations
without calibration input, then lift each joint into 3D using calibrated rays.
The stereo extractor uses the same weights across camera pairs without
taking calibration as input. The lifting network incorporates camera rays
into joint tokens to condition fusion across views on the capture geometry.
Temporal context and input from four views are used only for offline supervision.

Our contributions are:
\begin{itemize}
\item A procedure for constructing supervision through manual initialisation
in the target domain, multiview body fitting and contextual coordinate acceptance.
\item A corpus of recordings from four fisheye cameras and fitted SMPL pseudo-labels, covering
\draft{127 subjects and 18 activities} in the wild.
\item EgoRealMesh, which combines visual features derived from heatmaps and calibrated rays in
joint tokens for fusion across views and body recovery from one stereo pair.
\end{itemize}
The evaluation distinguishes reconstruction within the source domain from
transfer to a different camera setup. Pipelines trained on MoCap and on MoCap+EgoReal
are evaluated on UnrealegoRW without using its training images, with MoCap validation
measuring accuracy in the source domain. Component ablations examine calibrated
geometry; diagnostics of fitted labels are separated from network evaluation.

\section{Related Work}
\label{sec:related}

\paragraph{Egocentric body recovery}
Egocentric pose estimation addresses fisheye distortion, self-occlusion and
truncation~\cite{azam2024survey3degocentrichuman}. EgoCap and Mo2Cap2
\cite{rhodin2016egocap,xu2019mo2cap2} established wearable capture;
Ego3DPose, EgoTAP and EgoPoseFormer study limb cues, heatmap lifting and stereo
fusion~\cite{kang2023ego3dpose,kang2024egotap,yang2024egoposeformer,li2026egoposeformer}.
Mesh recovery uses sparse tracking, personalised avatars, probabilistic pose
models or fisheye RGB~\cite{jiang2024egoposer,chen2024egoavatar,cuevas2024simpleego,fish2mesh}.
Methods using temporal context or additional sensors have different observation requirements
\cite{hakada2025egorear,lee2025rewind,azam2026tsregotemporallyguidedstereo,escobar2025egocast}.
We use everyday recordings from four views to supervise recovery from one stereo pair.

\paragraph{General human models}
Parametric recovery and tracking in world coordinates provide body priors and
reasoning about camera motion~\cite{kanazawaHMR18,shin2023wham,Shen_2024}.
Sapiens2~\cite{khirodkarsapiens2} provides image predictions of the human body;
SAM~3D~Body~\cite{yang2026sam3dbody} supplies the comparison using individual images in
\cref{fig:teaser}. A partial view of the wearer at close range differs from a
fully observed external body, motivating manual initialisation in the target domain
(\cref{sec:intro}).

\paragraph{Supervision sources}
UnrealEgo and UnrealEgo2 provide synthetic body supervision, and UnrealegoRW
provides a benchmark with real images~\cite{unrealego,hakada2024unrealego2}.
EgoBody provides reference body capture~\cite{egobody}.
Large activity corpora broaden scene coverage
\cite{damen2020epickitchens,grauman2021ego4d},
while datasets focused on hands emphasise manipulation
\cite{liu2022hoi4d,chen2023hot3d,hoque2026egodexlearningdexterousmanipulation}.
EgoReal complements these sources by
constructing body pseudo-labels from four views of everyday motion. Its
evaluation references derived from optical capture and generated labels have distinct
roles and uncertainties (\cref{sec:exp_setup}).

\section{From Video to Training Supervision}
\label{sec:system}

\begin{figure*}[t]
    \centering
    \IfFileExists{RAL/figures/pipeline.pdf}{%
        \includegraphics[width=0.84\textwidth]{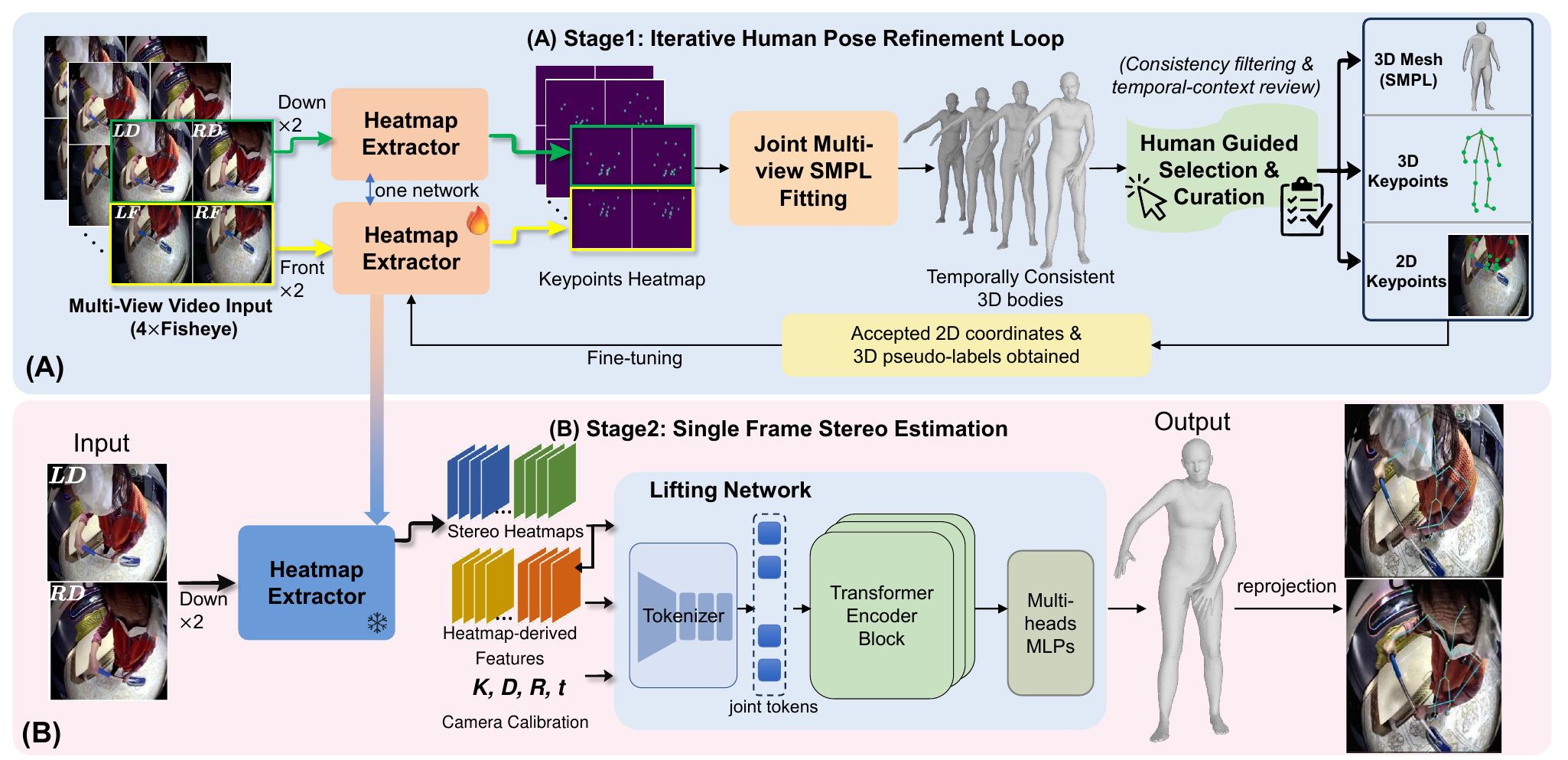}%
    }{%
        \includegraphics[width=0.84\textwidth]{figures/pipeline.pdf}%
    }
    \caption{\textbf{Supervision construction and stereo learning.}
(A) Manual seeds, multiview SMPL fitting and contextual review iteratively
expand supervision. (B) EgoRealMesh learns recovery from one stereo pair.}
\label{fig:pipeline}
\end{figure*}

Offline supervision construction uses four synchronised fisheye views and
temporal context; accepted coordinates and SMPL fits support iterative
extractor updates (\cref{fig:pipeline,sec:method}). At inference, EgoRealMesh
uses one stereo pair and its calibration to estimate pose, shape and root
placement in a common camera frame, without temporal windows or external
tracking. Optical capture supplies training in the source domain and evaluation
references, while labels in everyday environments come from the wearable rig alone.

\section{Wearable Capture and Dataset Construction}
\label{sec:dataset}

\begin{figure}[t]
    \centering
    \includegraphics[width=0.98\linewidth]{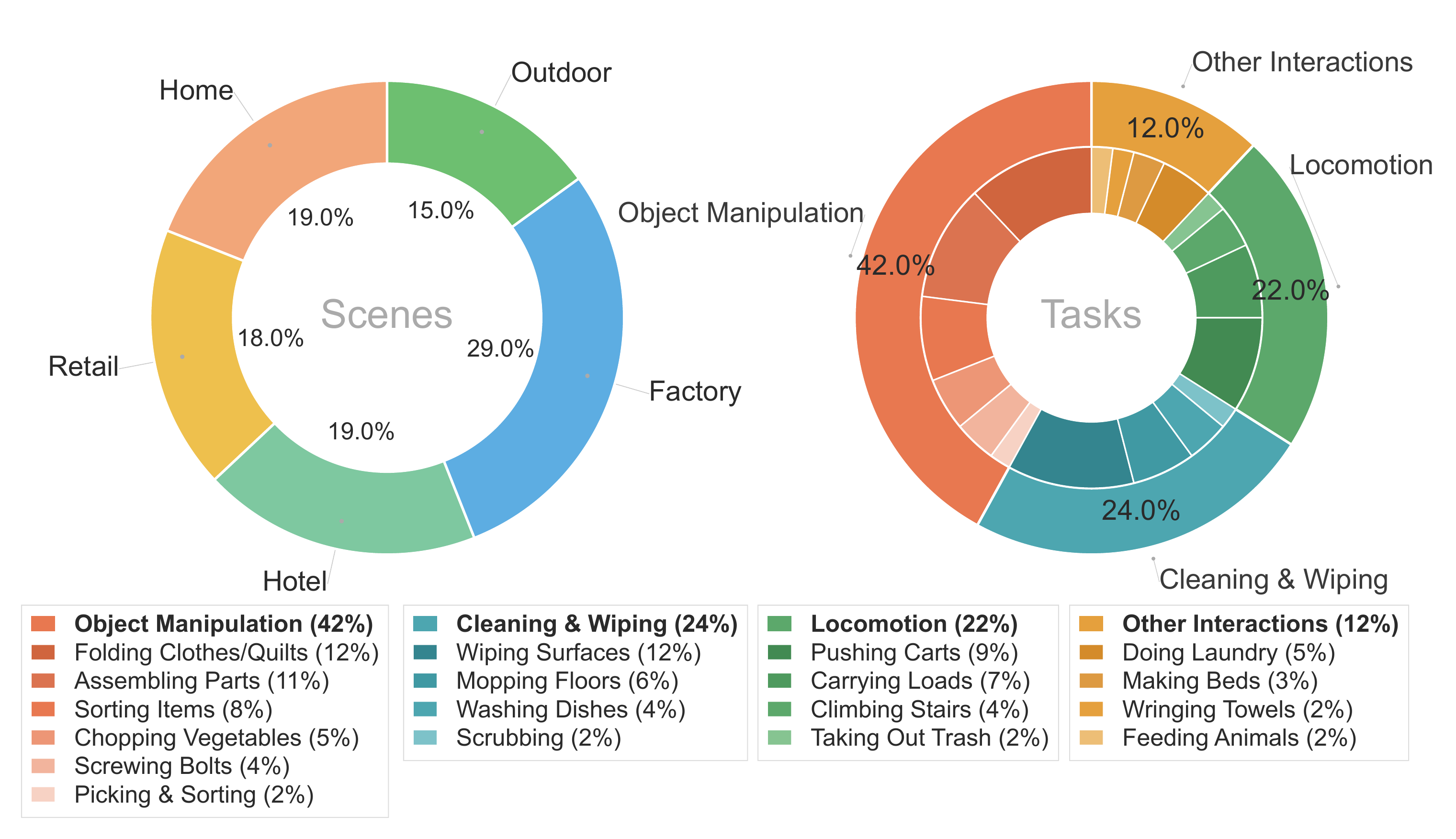}
    \caption{\textbf{Composition of EgoReal.} Recording scenes (left) and
    18 activities grouped into four motion families (right).}
    \label{fig:composition}
\end{figure}

\subsection{Capture rig}
\label{sec:hardware}

The rig is worn on the head and carries four synchronised fisheye cameras
(\cref{fig:teaser}). Two point downward at $1280\times960$ and observe
the torso, legs and feet; these two are the input to
EgoRealMesh. Two point forward at $1920\times1200$ and provide detailed
views of the hands and manipulated objects for annotation. Streams retain
their native resolutions. Calibration provides each camera's intrinsics
$\mathbf{K}_c$, the Kannala-Brandt distortion coefficients $\mathbf{D}_c$, and
the rotation $\mathbf{R}_c$ and translation $\mathbf{t}_c$ that place that
camera in a single head frame shared by all four.

\subsection{Scale, scenes and activities}
\label{sec:stats}

\draft{The curated dataset contains 2.0 million synchronised samples
from 127 subjects performing 18 activities. Each sample comprises four camera
images captured at the same time.}
It spans five scene categories, including cluttered industrial and retail
spaces (\cref{fig:composition}). Activities cover locomotion, object interaction,
cleaning and motion involving self-occlusion across clothing styles and seasons.
Recordings carry fitted SMPL pseudo-labels; training subsets are listed in
the experiment manifests.

\subsection{Annotation pool}
\label{sec:curation}
Manual seeds initialise the annotation pool (\cref{sec:seed}); contextual review
and reprojection screening expand it with accepted coordinates and body fits
(\cref{sec:review}). Screening can underrepresent unusual poses and severe
occlusions.

\paragraph{Consent and privacy}
Collection followed an internal institutional data governance and privacy
protocol, without approval from an external ethics board. Wearers gave written consent
for recording and public release and were compensated. Released images
de-identify wearer and bystander faces. Data, labels and code are planned for
research release; surveillance and re-identification uses are discouraged.

\section{Multiview Annotation and Stereo Pose Inference}
\label{sec:method}

Each stage supplies supervision that the preceding observations alone do
not provide. We first initialise the 2D extractor for our domain, then fit a
body across views and time, and finally review coordinates before reusing
them. The accepted 3D fits train the model that uses one stereo pair.

\subsection{Manual initialisation of 2D supervision}
\label{sec:seed}

We manually annotate approximately 30k images from the target domain to
start extractor training. For visible joints, annotators locate coordinates
using image evidence from the body. For invisible joints, they infer 2D
positions from visible body structure, context and experience. We distinguish
\emph{annotations grounded in image evidence} from \emph{contextually inferred
annotations} by their source of evidence; the latter initialise learning but
are not precise directly observed ground truth.

Initialisation here concerns keypoint supervision in the target domain. The extractor
uses a pretrained visual backbone, and subsequent fitting uses pretrained
body priors.

\subsection{Fisheye 2D extractor}
\label{sec:extractor}

\begin{figure}[t]
\centering
\includegraphics[width=.88\columnwidth]{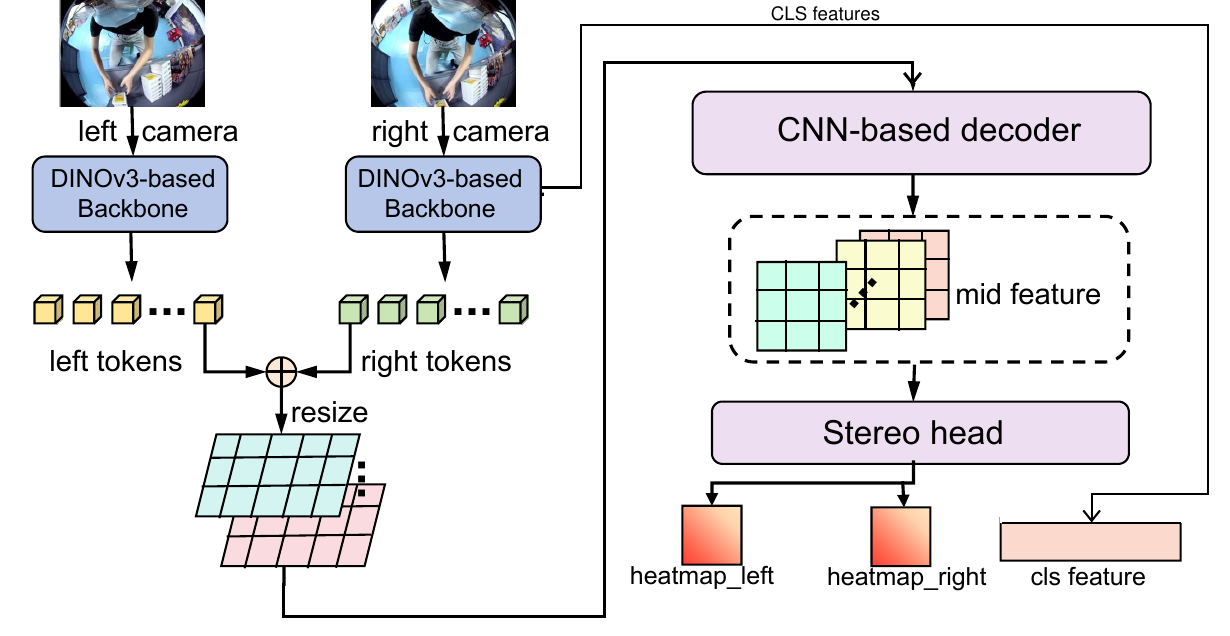}
\caption{\textbf{Shared stereo extractor.} Fused DINOv3 features predict
joint heatmaps and limb directions for both views.}
\label{fig:extractor_detail}
\end{figure}

The extractor maps a stereo pair $\{\mathbf{I}_l,\mathbf{I}_r\}$ to a 2D
description of the body. A frozen DINOv3 backbone \cite{simeoni2025dinov3}
produces patch features for each view; the two are concatenated along channels
and decoded by a convolutional head. This shared stereo extractor has no
explicit intrinsic, distortion or extrinsic calibration input, so the same
architecture and weights serve the downward and forward pairs. This interface separates observation extraction in image coordinates
from geometric lifting; accuracy still depends on the visual training
distribution. The decoder fuses both views rather than treating them as
independent monocular estimates (\cref{fig:extractor_detail}).

For each view the head emits $J=15$ joint heatmaps and $L=14$ limb orientation
fields, and the orientation of a limb is written as the pair
$(\cos\alpha_l,\sin\alpha_l)$ so that it stays continuous across the wrap at
$\pm\pi$. Stacking both views gives
$\hat{\mathbf{H}}\in\mathbb{R}^{86\times64\times64}$, since
$2\times(15+2\cdot14)=86$. The orientation fields supplement joint locations with local articulation
information. For overlapping limbs, thigh orientation helps associate a
candidate knee location. \Cref{sec:exp_ablation} evaluates this cue.

Continuous anchors $\hat{\mathbf{p}}_j\in\mathbb{R}^2$ come from soft-argmax
with temperature scaling. Taking the spatial expectation after softmax
normalisation recovers subpixel positions from the $64\times64$ grid. The geometric supervision terms are
\begin{equation}
\mathcal{L}_{\text{geom2D}}=\!\!\sum_{v\in\{l,r\}}\!\!\Big[\mathcal{L}^{v}_{\text{hm}}
+2\,\mathcal{L}^{v}_{\text{coord}}
+\lambda_{\text{limb}}\mathcal{L}^{v}_{\text{limb}}\Big] .
\label{eq:loss2d}
\end{equation}
Here $\mathcal{L}^{v}_{\text{hm}}$ is the penalty-reduced focal loss
\cite{law2018cornernet, zhou2019objects} on the joint channels of view $v$,
with exponents $\alpha=2$ on the predicted value and $\beta=4$ on the target;
$\mathcal{L}^{v}_{\text{coord}}=\sum_j\max(0,\|\hat{\mathbf{p}}^v_j-\mathbf{p}^{v}_j\|_1-\tau_{\mathrm{coord}})$
is an $\ell_1$ term on the anchors with a dead zone $\tau_{\mathrm{coord}}$ in the
heatmap grid to limit sensitivity to annotation noise.
\draft{We set $\tau_{\mathrm{coord}}=3$ pixels on the heatmap grid.}
The limb loss
$\mathcal{L}^{v}_{\text{limb}}$ is a squared error on the orientation fields,
with $\lambda_{\text{limb}}=10$. The coordinate term has weight 2 and supervises continuous anchors in
addition to the discrete heatmap targets. Losses for each joint use the existing annotation validity masks, and
within each batch the fraction of samples with the highest losses is dropped, which keeps
a few mislabelled frames from steering the update.

\subsection{Joint Multiview SMPL Fitting}
\label{sec:optimiser}

At each time step, one SMPL body jointly explains observations from all four
calibrated views, coupling joint estimates through the body model. Temporal
regularisation links neighbouring poses. Subject shape is estimated during
an initial pose--shape--pose optimisation schedule and then fixed across
subsequent temporal windows. We write the body joints as
$\mathbf{J}^{t}_{\text{3D}}=\mathcal{M}(\boldsymbol{\beta},\boldsymbol{\theta}^{t},\boldsymbol{\gamma}^{t})$~\cite{SMPL:2015},
where $\boldsymbol{\beta}$ are the shape coefficients, $\boldsymbol{\theta}$
the joint rotations, $\boldsymbol{\gamma}$ the root translation, and
$\mathcal{M}$ the differentiable SMPL map. Over a temporal window $\mathcal{W}$
we optimise $\{\boldsymbol{\theta}^{t},\boldsymbol{\gamma}^{t}\}_{t\in\mathcal W}$
with $\boldsymbol{\beta}$ fixed, minimising
\begin{equation}
E=\lambda_{\text{2D}}E_{\text{reproj}}+\lambda_{\text{prior}}E_{\text{prior}}
+\lambda_{\text{sm}}E_{\text{sm}}+\lambda_{\text{reg}}E_{\text{reg}} .
\label{eq:energy}
\end{equation}
The data term
$E_{\text{reproj}}=\sum_{t\in\mathcal W}\sum_{c,j}w_{cj}\,\|\Pi_c(\mathbf{J}^{t}_{\text{3D},j})-\hat{\mathbf{p}}^{t}_{cj}\|$
projects each 3D joint into every view through the calibrated Kannala-Brandt
model $\Pi_c$, parameterised by $(\mathbf K_c,\mathbf D_c,\mathbf R_c,\mathbf t_c)$,
and compares it with the anchor from \cref{sec:extractor}. The
weights $w_{cj}$ raise the influence of knees, ankles and feet, because an
egocentric view foreshortens the legs so strongly that an unweighted fit trades
them away for a better torso. For $E_{\text{prior}}$ we use DPoser
\cite{lu2023dposer}, whose denoising score residual replaces the VAE latent
penalty of VPoser \cite{SMPL-X:2019}; the two priors are compared in
\cref{sec:exp_labels}.
$E_{\text{sm}}$ penalises second differences of joint positions in time, and
$E_{\text{reg}}$ holds the transform between the head and camera near its calibrated value.
We first optimise pose, then estimate shape and refine pose. We then fix
$\boldsymbol{\beta}$ while optimising poses over overlapping temporal windows
to encourage continuity at window boundaries.

\begin{figure}[t]
\centering
\includegraphics[width=\linewidth]{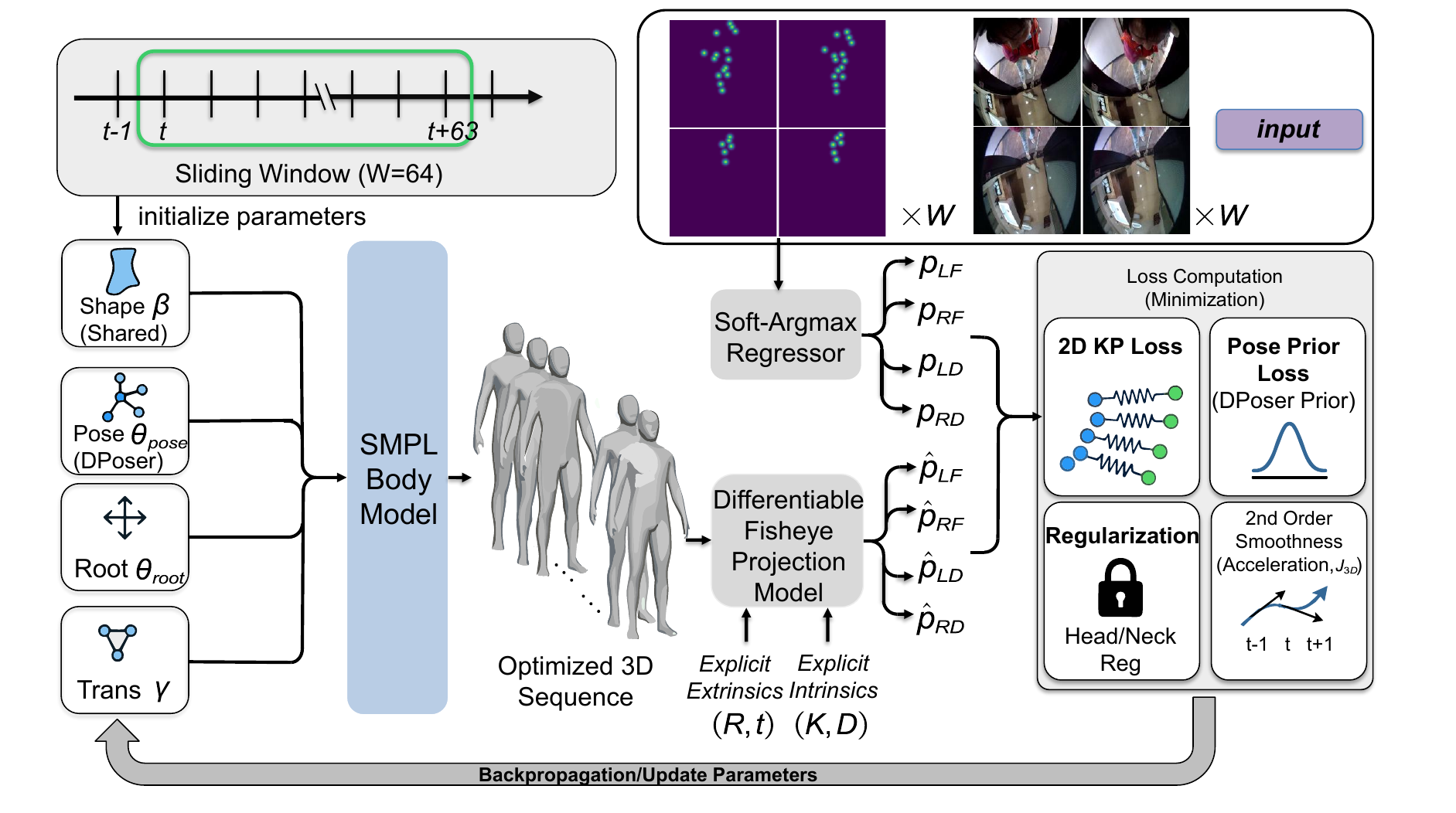}
\caption{\textbf{Joint fitting across views and time.} Four views constrain
SMPL with fixed shape, temporal regularisation, pose priors and a constraint
between the head and camera.}
\label{fig:fitting_detail}
\end{figure}

\subsection{Contextual verification and iterative expansion}
\label{sec:review}

Reviewers inspect temporally contiguous clips to verify candidate joint
locations, retaining contextually supported coordinates even when predicted
confidence is low. Accepted coordinates supervise subsequent extractor
updates. Confidence remains the peak of the model's sigmoid joint heatmap;
spatial softmax is used separately in lifting for coordinate estimation and feature pooling.

Accepted image coordinates provide targets for the next extractor update,
and accepted SMPL fits provide 3D pseudo-labels and their calibrated 2D
projections. The updated extractor supplies candidates for another fitting
pass, followed by contextual review and screening for reprojection consistency.
The extractor remains fixed within a fitting pass and is retrained between
rounds. This loop expands the accepted annotation pool while keeping all
inferred labels distinct from independently acquired reference measurements.

\subsection{EgoRealMesh}
\label{sec:net}

EgoRealMesh combines \emph{shared 2D observations without calibration input}
with \emph{3D lifting of each joint using calibrated rays}. The first layer extracts
stereo visual evidence in image coordinates. The second embeds calibrated
lines of sight at the joint level, allowing a common lifting architecture
to use the geometry of each setup instead of relying solely on image
appearance or 2D coordinates. This interface supports use across setups;
its measured accuracy depends on the training and evaluation setups.

The model maps one stereo pair to SMPL parameters using the trained
extractor of \cref{sec:extractor}. Its DINOv3 backbone and convolutional head
are \emph{frozen} in evaluation mode, as are the SMPL body and VPoser decoder.
Only lifting parameters are updated.

\paragraph{Inputs from the extractor} The frozen extractor supplies, per view,
the heatmaps $\hat{\mathbf{H}}$, the anchors
$\hat{\mathbf{p}}_j$ and detection confidences
$s_j=\max_{\mathbf u}\hat H_j(\mathbf u)$, where
$\hat H_j=\mathcal R[\sigma(z_j)]$, $z_j$ denotes heatmap logits and
$\mathcal R$ bilinearly resamples to the lifting grid.
Spatial softmax is applied separately to these heatmaps for coordinate
estimation and feature pooling. The reported lifting configuration projects
these heatmaps conditioned on both views into a spatial feature map
$\mathbf F_v=g_H(\hat{\mathbf H}_v)$ for each view $v$; it does not add the
decoder's intermediate feature map. The two backbone \texttt{[CLS]} tokens
provide optional global visual context during fusion; the transfer protocol
masks both tokens in half of the training samples and omits them at evaluation
(\cref{sec:exp_transfer}).

\paragraph{Training with virtual cameras for transfer}
The transfer study in \cref{sec:exp_transfer} reprojects training bodies into
virtual calibrated cameras. After a rigid mounting transform, a sampled
body displacement $\boldsymbol\delta$ gives
$\mathbf J'_L=\mathbf J_L+\boldsymbol\delta$ and
$\mathbf J'_R=\mathbf R_{LR}\mathbf J'_L+\mathbf t_{LR}$.
The same displacement is applied to 3D observation proxies derived from detector outputs
before fisheye projection; their ranges come only from source training labels.
Heatmaps for each joint undergo a local translation approximation, and limb
orientations follow the projected endpoints. Intrinsics and stereo geometry
stay fixed during body translation. Source RGB images are not rendered anew;
the original CLS tokens are retained when not masked. Training with virtual cameras
applies to the transfer study, not the historical results using all three datasets.

\paragraph{Joint tokens} For joint $j$ in a given view we build a token
$\mathcal{T}_j\in\mathbb{R}^{256}$ as a sum of embeddings,
\begin{equation}
\begin{aligned}
\mathcal{T}_j=\;&\underbrace{\mathrm{Pool}\big(\mathbf F_v,\hat{\mathbf{H}}_j\big)}_{\text{visual evidence}}
+\underbrace{\gamma(\hat{\mathbf{p}}_j)+\psi(\boldsymbol{\ell}_j)}_{\text{geometry}}\\[1pt]
&+\underbrace{\phi(s_j)+\eta(o_j)}_{\text{confidence and validity}}
+\underbrace{\mathbf{e}_{\text{view}}+\mathbf{e}_{\text{pair}}}_{\text{indexing}}
+\underbrace{\rho(\mathbf{d}_j)}_{\text{optional}} .
\end{aligned}
\label{eq:token}
\end{equation}
$\mathrm{Pool}(\cdot)$ pools the projected feature map $\mathbf F_v$ using
heatmap weights, with $g_H$ a learned $1\times1$ projection to the token width. A spatial softmax of channel $\hat{\mathbf{H}}_j$ weights
the full grid, tying the pooled representation to that joint's evidence.
$\gamma(\cdot)$ is a Fourier encoding of the subpixel coordinate
$\hat{\mathbf{p}}_j$, $\phi(s_j)$ embeds the confidence so the network can tell
a firm detection from a guess. The binary indicator
$o_j=\mathbf{1}[s_j\geq0.36]$ records whether the heatmap peak meets the
observation threshold, and $\eta$ embeds it.
The terms $\mathbf{e}_{\text{view}}$ and $\mathbf{e}_{\text{pair}}$ encode
left/right view and the front/downward pair role, respectively. RW evaluation
and virtual RW training both use the existing embedding for the front pair (index 0);
no embedding specific to the RW device is introduced. Its actual geometry enters
through the calibrated rays.

The ray embedding $\psi(\boldsymbol{\ell}_j)$ exposes camera geometry.
Inverting the calibrated fisheye model gives a unit direction $\mathbf u_j$;
after rotating this direction into the left camera frame and expressing
camera centre $\mathbf o_c$ in that same frame, the Pl\"ucker ray
is $\boldsymbol{\ell}_j=(\mathbf u_j,\mathbf o_c\times\mathbf u_j)\in\mathbb R^6$.
It specifies the joint's possible line of sight, leaving depth to be inferred
from both views and body structure. Changing calibration changes this input;
robustness on unseen rigs requires separate evaluation.
$\rho(\mathbf{d}_j)$ is an optional embedding of the decoded 2D bone
orientation at $j$, taken from the limb fields, and \cref{sec:exp_ablation}
measures what it adds. The coordinate and ray terms are gated by the detection
confidence, so a joint whose heatmap peak remains below $0.36$ can retain appearance and confidence while its coordinate and ray terms are
suppressed. Its estimate then depends on visual context, other joint tokens and the body
prior. Low confidence can occur under occlusion or truncation; it is not a
direct visibility measurement.

\paragraph{Fusion across views} Cross-attention lets the tokens from the left view
attend to the tokens from the right view, combining appearance and ray constraints
across the stereo observations.
The fused tokens, together with the DINOv3 \texttt{[CLS]} tokens when present,
pass through a self-attention encoder. The pooled output
regresses a VPoser latent $\mathbf{z}$ with 32 dimensions for the body pose, the
shape $\boldsymbol{\beta}$, the root translation $\mathbf{t}$ and the root
orientation $\boldsymbol{\varphi}$. Decoding $\mathbf{z}$ through the fixed
VPoser and feeding the result to SMPL gives the posed mesh and the joints
$\hat{\mathbf{J}}$. Note the asymmetry with \cref{sec:optimiser}: the optimiser
uses DPoser as a score-based regulariser, whereas the network predicts in the
VPoser latent space, which gives it a compact pose output to
regress.

\draft{Tokens have width 256, with six Fourier frequency bands. Fusion uses
three cross-attention and five self-attention layers, eight heads and a
feed-forward width of 1024. Temperatures are 30 for heatmap pooling and 80
for soft-argmax.}

\paragraph{Training objective} With
$\mathbf{J}^{*},\mathbf{z}^{*},\boldsymbol{\beta}^{*},\mathbf{t}^{*},\boldsymbol{\varphi}^{*}$
the available targets from reference data or accepted pseudo-labels, the objective is
\begin{equation}
\begin{aligned}
\mathcal{L}=\;& w_{\text{J}}\,\mathcal{L}_{\text{J}}
+w_{\text{z}}\,\mathcal{L}_{\text{z}}
+w_{\beta}\,\mathcal{L}_{\beta}
+w_{\text{t}}\,\mathcal{L}_{\text{t}}
+w_{\varphi}\,\mathcal{L}_{\varphi}\\
&+w_{\text{2D}}\,\mathcal{L}_{\text{proj}}
+w_{\text{pz}}\|\mathbf{z}\|^{2}
+w_{\text{p}\beta}\|\boldsymbol{\beta}\|^{2} .
\end{aligned}
\label{eq:loss3d}
\end{equation}
$\mathcal{L}_{\text{J}}$ is the mean per-joint position error between
$\hat{\mathbf{J}}$ and $\mathbf{J}^{*}$ over the 15 target joints.
$\mathcal{L}_{\text{z}},\mathcal{L}_{\beta},\mathcal{L}_{\text{t}}$ and
$\mathcal{L}_{\varphi}$ are smooth $\ell_1$ errors on the four regressed
quantities, applied only to samples whose pseudo-label actually carries SMPL
parameters, since some sources provide 3D joints without them.
$\mathcal{L}_{\text{proj}}$ projects $\hat{\mathbf{J}}$ into both views through
the calibrated fisheye model and compares the result, in normalised image
coordinates, with the 2D anchors, each joint weighted by its confidence. The
last two terms keep the latent and the shape near the origin of their priors.
The weights are $w_{\text{J}}=18.8$, $w_{\text{z}}=0.2$, $w_{\beta}=0.1$,
$w_{\text{t}}=w_{\varphi}=0.15$, $w_{\text{2D}}=10$, $w_{\text{pz}}=0.02$ and
$w_{\text{p}\beta}=0.005$. Where fitting energy filtering is enabled,
$w_s=\mathrm{clip}\big((\tau_E-E)/\tau_E,\,0.05,\,1\big)$ with $\tau_E=500$;
samples with $E>\tau_E$ are excluded. Otherwise, $w_s=1$.
In \cref{eq:loss3d}, $w_s$ weights the joint, available parameter and
reprojection losses before batch reduction, but not the latent or shape priors.
The transfer training of \cref{sec:exp_transfer} uses $w_s$ only in
$\mathcal{L}_{\text{J}}$. These weights derive from fitting energies, not
human confidence adjustments.

The extractor remains frozen: all terms in \cref{eq:loss3d} update only the
lifting network, and reprojection constrains its predicted body against the
extracted observations.

\section{Experimental Evaluation}
\label{sec:experiments}

We evaluate fitted labels, body recovery on MoCap and transfer to RW,
separating fitting diagnostics from network accuracy against real references.

\subsection{Evaluation Protocol and Reference Definitions}
\label{sec:exp_setup}

\textbf{UnrealegoRW}~\cite{hakada2024unrealego2} supplies real stereo
images and reference poses. We use its official test split, excluding one
fixed metadata calibration anchor. \textbf{MoCap} uses the same wearable
camera setup as EgoReal, with additional optical motion capture measurements
fitted to reference joints from body models. Its validation recordings do not overlap
training images or segments. MoCap validation data were used during method
development. These recordings measure validation accuracy in the source
domain, not performance on an untouched test set.
EgoReal training labels are fitted pseudo-labels, not optical references.
Exact sample inventories are recorded in the evaluation manifests.

MoCap extractor annotations use fits of C3D markers to SMPL-H through MoSh++~\cite{AMASS:2019}.
The 3D network evaluations in \cref{tab:datavalue} instead use the earlier
canonical SMPL-H joints converted from BVH exported by optical capture.
Camera timestamps select the nearest samples of the 120\,Hz reference;
tracked camera transforms express the joints in the camera frame. Samples
with missing camera tracking are filled from the nearest valid frame.
These cached body model references inherit errors from conversion and timestamp alignment and differ from directly measured marker positions.
Results under the current protocol in \cref{tab:datavalue}(a) use the same 15 joints, with SMPL
indices $[12,16,17,18,19,20,21,1,2,4,5,7,8,10,11]$.
Hip-relative MPJPE ($\MPJPEr$) subtracts each body's hip midpoint, without
fitting rotation or scale. PA-MPJPE ($\PAMPJPE$) additionally fits a similarity
transform. Absolute MPJPE ($\MPJPEa$) measures joint distances in the camera
frame without alignment; neck-relative MPJPE ($\MPJPEn$) is used only for
label fitting. All errors are in millimetres. Within each configuration in
\cref{tab:datavalue}(a), the same checkpoint and inference settings are used
on MoCap and RW. The legacy M-only pipelines are reported separately in
\cref{tab:datavalue}(b), with explicit joint sets and input conventions.

\subsection{Diagnostic Evaluation of Fitted Labels}
\label{sec:exp_labels}

\begin{table}[t]
\centering
\caption{\textbf{Fitting diagnostic on a selected subset.}
``Oracle 2D'' uses projected MoCap joints, while ``Deployed'' uses extractor
predictions. Errors are in millimetres; relative error uses the neck.
Temporal alignment and segment selection use the reference poses.}
\label{tab:labels}
\resizebox{\columnwidth}{!}{%
\begin{tabular}{llccc}
\toprule
\textbf{2D input} & \textbf{Fitting method} & $\PAMPJPE$ & $\MPJPEn$ & $\MPJPEa$ \\ \midrule
\multirow{2}{*}{Oracle 2D} & Ours (DPoser prior) & \textbf{12.4} & \textbf{32.3} & \textbf{30.4} \\
                                        & Ours (VPoser prior) & 19.4 & 36.0 & 36.5 \\ \midrule
\multirow{2}{*}{\textbf{Deployed}}      & Ours (DPoser prior) & 32.9 & \textbf{51.0} & \textbf{51.6} \\
                                        & Ours (VPoser prior) & \textbf{31.3} & 52.6 & 54.1 \\ \bottomrule
\end{tabular}%
}
\end{table}

\Cref{tab:labels} compares SMPL fits using four views with joints derived from optical capture.
With projected reference 2D inputs, our fitter with a DPoser prior reaches
12.4\,mm PA-MPJPE;
extractor predictions yield 32.9\,mm PA-MPJPE and 51.6\,mm absolute MPJPE.
On this selected subset, replacing extractor predictions with reference
projections reduces fitting error; residual error remains even with oracle
2D inputs. Temporal offsets minimise error against the reference pose; segments above
55\,mm PA-MPJPE or near the boundary of the offset search are excluded.
The sequences also overlap extractor
validation. These are conditional diagnostics, rather than independent
estimates of label accuracy under independently fixed synchronisation.

\subsection{Transfer Using Target Calibration}
\label{sec:exp_transfer}

We compare training on MoCap alone (M) and with a fixed subset
of EgoReal pseudo-labels (M+E). For each EgoRealMesh configuration, we train
a separate 2D extractor using only its corresponding source domains.
We then freeze it and train the corresponding lifting network on the same
domains: M or M+E. Neither setting uses RW images or pose labels for training.
Target calibration defines virtual cameras that consistently transform
bodies and predicted 2D observations without rendering RGB images. Inference
uses RW images and calibration. RW diagnostics informed the mounting
transform; this transfer therefore uses knowledge of the target setup.

EgoRealMesh retains the native setup for half of its training samples and
uses a virtual setup for the remainder (\cref{sec:net}). The RW mounting
transform includes a $180^\circ$ rotation about the optical axis relative to our forward
camera. Relative rotations and translations between cameras vary by $\pm3^\circ$ and
$\pm5$\,mm per axis; virtual body displacements span $\pm25$\,cm laterally
and vertically and $\pm10$\,cm in depth. Observations and targets follow
the same sampled geometry.

EgoTAP and Ego3DPose train their own 2D and 3D networks from random
initialisation, transporting predicted heatmaps and limb maps with the same
geometry rule. Ego3DPose uses 15 joints, pose gradients through its rotation
branch, and no auxiliary losses for local rotations or heatmap reconstruction.
EgoPoseFormer and monocular Fish2Mesh retain native RGB inputs without
generation of virtual images. EgoPoseFormer uses calibrated anchor projection
and, except for its legacy MoCap M evaluation, a pelvis origin derived from
the reference. Evaluations using this reference input are marked with an asterisk.
Its legacy M-only model uses ImageNet pretraining, whereas its M+E model
is randomly initialised. Fish2Mesh predicts through an SMPL decoder. EgoRealMesh retains each source
pipeline's frozen extractor, pretrained DINOv3 backbone and VPoser decoder.

We compare complete pipelines, not architectures under identical conditions.
Each training configuration uses its selected lifting checkpoint for both
MoCap and RW evaluation. Configurations and checkpoint hashes accompany the results.

\subsection{Source Accuracy and Transfer across Setups}
\label{sec:exp_datavalue}

\begin{table}[t]
\centering
\caption{\textbf{Source accuracy and transfer using target calibration.}
Hip-relative MPJPE and PA-MPJPE (PA) on MoCap validation and RW test
(mm; lower is better), without RW training images.
(a) Current evaluations on 15 joints; each row uses the same checkpoint on
both datasets. (b) Legacy M-only pipelines, separate from the M+E comparisons.
$*$: reference pelvis input. $\dagger$: 16 targets, including a placeholder
MoCap head. $\ddagger$: re-evaluation on 15 joints with the legacy placeholder origin.}
\label{tab:datavalue}
\resizebox{\columnwidth}{!}{%
\setlength{\tabcolsep}{3pt}
\begin{tabular}{llrrrr}
\toprule
\multicolumn{6}{l}{\textbf{(a) Current trained pipelines}}\\
 & & \multicolumn{2}{c}{MoCap val.} & \multicolumn{2}{c}{RW test} \\
\cmidrule(lr){3-4}\cmidrule(lr){5-6}
Method & Train & $\MPJPEr$ & PA & $\MPJPEr$ & PA \\ \midrule
\multirow{2}{*}{Ego3DPose~\cite{kang2023ego3dpose}} & M & 197.8 & 119.5 & 576.0 & 211.3 \\
 & M+E & 135.6 & 99.3 & 486.2 & 152.7 \\
\multirow{2}{*}{EgoTAP~\cite{kang2024egotap}} & M & 52.1 & 42.9 & 463.4 & 213.0 \\
 & M+E & 69.4 & 53.1 & 514.2 & 195.5 \\
\multirow{2}{*}{\textbf{EgoRealMesh}} & M & 54.6 & 44.1 & 144.3 & 105.9 \\
 & M+E & 54.0 & 44.1 & 121.3 & 85.9 \\
Fish2Mesh~\cite{fish2mesh} & M+E & 110.7 & 82.5 & 478.6 & 141.5 \\
EgoPoseFormer$^{*}$~\cite{yang2024egoposeformer} & M+E & 98.2 & 82.6 & 493.7 & 145.1 \\
\midrule
\multicolumn{6}{l}{\textbf{(b) Legacy M-only pipelines}}\\
Fish2Mesh & M & $73.1^{\dagger}$ & $61.2^{\dagger}$ & $448.7^{\dagger}$ & $185.1^{\dagger}$ \\
EgoPoseFormer & M & $55.9^{\ddagger}$ & $41.3^{\ddagger}$ & $545.0^{*\dagger}$ & $170.1^{*\dagger}$ \\
\bottomrule
\end{tabular}}
\end{table}

EgoRealMesh maintains comparable accuracy in the source domain while improving
RW transfer under M+E training (\cref{tab:datavalue}(a)): MoCap hip-relative
MPJPE changes from 54.6 to 54.0\,mm; on RW, hip-relative MPJPE decreases
from 144.3 to 121.3\,mm and PA-MPJPE from 105.9 to 85.9\,mm.
The benefit of additional
EgoReal supervision varies across architectures: Ego3DPose improves both RW
metrics (576.0 to 486.2\,mm hip-relative MPJPE; 211.3 to 152.7\,mm PA-MPJPE),
whereas EgoTAP improves PA-MPJPE (213.0 to 195.5\,mm) but increases
hip-relative MPJPE (463.4 to 514.2\,mm).

Recovery in the source domain alone does not ensure transfer: EgoTAP trained on M
obtains 52.1\,mm on MoCap validation but 463.4\,mm on RW. The large RW errors
of the baseline pipelines indicate limited transfer under these protocols.
Legacy M-only Fish2Mesh and EgoPoseFormer results in
\cref{tab:datavalue}(b) use different training and evaluation conventions and
do not measure the effect of adding EgoReal to their current M+E pipelines.
Together, the results suggest that additional supervision from everyday environments is
particularly useful when combined with a representation that handles varying
observation geometry. Backbone pretraining, body priors and training procedures
also differ, so these comparisons do not isolate the contribution of rays.

The earlier EgoRealMesh checkpoint trained on all three datasets achieves
83.3\,mm hip-relative MPJPE on RW. This includes RW training data and does
not measure the transfer gains above.

\begin{figure}[t]
    \centering
    \includegraphics[width=\columnwidth]{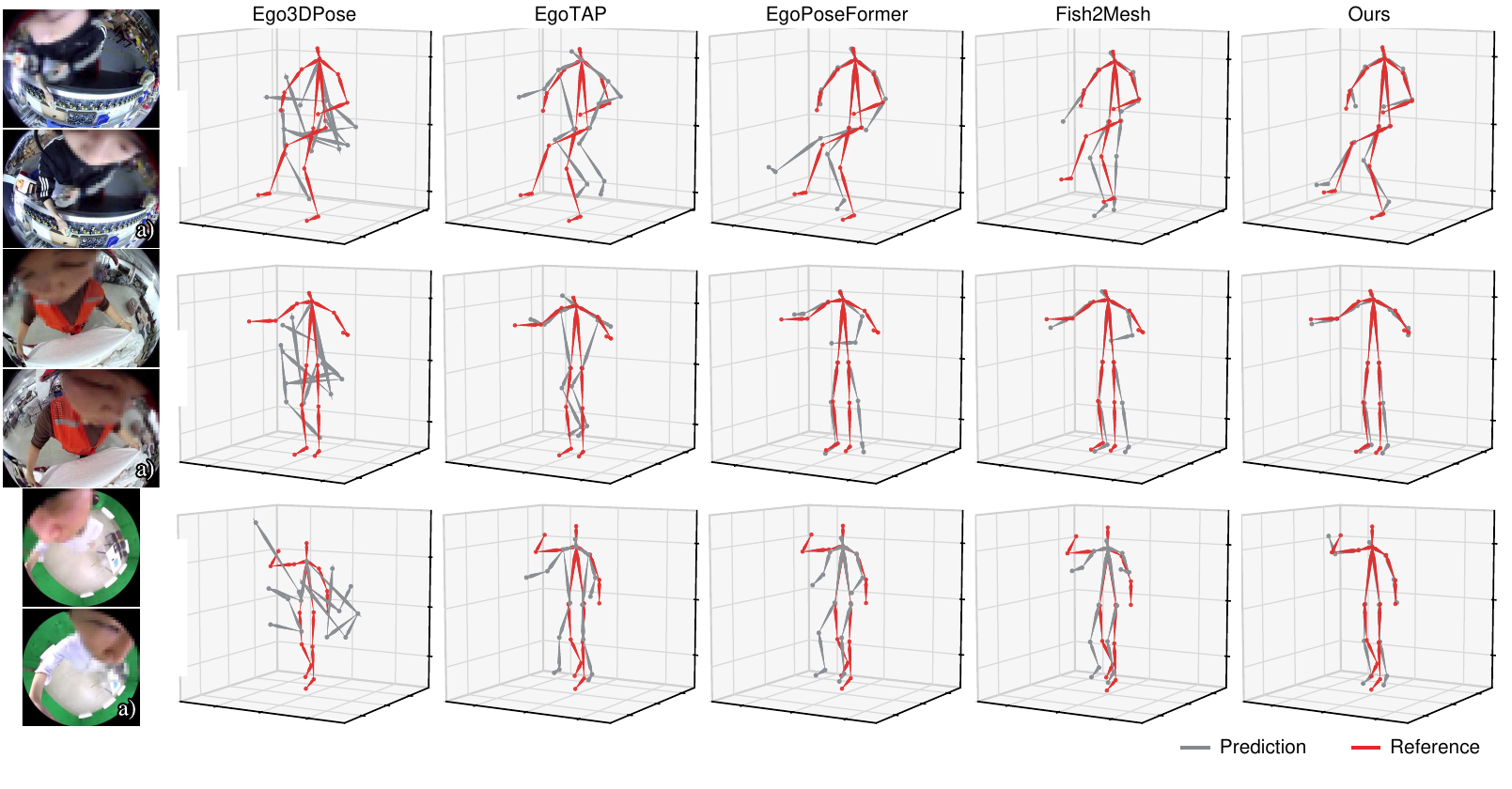}
    \caption{\textbf{Joint training on all three datasets.} Predictions (grey) and references (red):
    two EgoReal examples with pseudo-labels and one RW example.}
    \label{fig:qual}
\end{figure}

\Cref{fig:qual} illustrates self-occlusion, crossed legs and truncation using
the earlier checkpoints trained on all three datasets; agreement with EgoReal pseudo-labels
is a qualitative diagnostic.

\subsection{Contribution of Geometric and Articulation Cues}
\label{sec:exp_ablation}

\begin{table}[t]
\centering
\caption{\textbf{Component ablation} of the historical M+R+E model on
MoCap validation and RW test references. Hip-relative MPJPE and its increase
$\Delta$ are in millimetres; lower is better.}
\label{tab:ablation}
\resizebox{\columnwidth}{!}{%
\begin{tabular}{l cc cc}
\toprule
 & \multicolumn{2}{c}{\textbf{MoCap}} & \multicolumn{2}{c}{\textbf{UnrealegoRW}} \\
\cmidrule(lr){2-3}\cmidrule(lr){4-5}
\textbf{Variant} & $\MPJPEr$ & $\Delta$ & $\MPJPEr$ & $\Delta$ \\ \midrule
Full (rays, Fourier, limb direction) & \textbf{50.3} & --- & \textbf{83.3} & --- \\
\quad without limb direction token & 53.0 & $+2.7$ & 86.8 & $+3.5$ \\
\quad without ray embedding & 51.3 & $+1.0$ & 97.1 & $+13.8$ \\
\quad without Fourier coordinate encoding & 55.0 & $+4.7$ & 87.3 & $+4.0$ \\ \bottomrule
\end{tabular}%
}
\end{table}

\Cref{tab:ablation} removes one cue at a time from the earlier model trained on all three datasets. Removing ray encoding increases RW error by 13.8\,mm; removing limb
direction or Fourier coordinates also increases error on both datasets.
These results support the geometric representation within the training domains.
The earlier RW branch used only its left camera ray, whereas the transfer
study uses both calibrated rays. Smaller differences are observations from single runs.

\section{Discussion and Conclusion}
\label{sec:conclusion}

EgoReal constructs egocentric 3D supervision through manual seeds,
multiview SMPL fitting and contextual verification. EgoRealMesh combines
shared 2D observations with calibrated rays for stereo body recovery.
Using target calibration but no RW training images, MoCap+EgoReal training
achieves 121.3\,mm hip-relative MPJPE on RW versus 144.3\,mm with MoCap alone,
while retaining comparable MoCap validation accuracy. These results support
egocentric supervision for recovery across capture configurations.

Accuracy depends on calibration, synchronisation and inferred hidden joints;
pseudo-label errors can persist. Broader scene and interaction coverage could
bring motion capture beyond dedicated capture volumes into everyday life.

\bibliographystyle{IEEEtran}
\bibliography{reference}
\end{document}